# Dual-Stream Text-Guided Generation for Paired Radiographs and Segmentation Masks in Low-Data Settings

Xingyue Fu [a], Euijoon Ahn [b,c,*], Michael Fulham [a,d], Jinman Kim [a,*]

[a.] Biomedical Data Analysis and Visualisation (BDAV) Lab, School of Computer Science, The University of Sydney, Sydney, Australia

[b.] College of Science and Engineering, James Cook University, Cairns, QLD 4870, Australia

[c.] Centre for AI and Data Science Innovation, James Cook University, Cairns, QLD 4870, Australia

[d.] Department of Molecular Imaging, Royal Prince Alfred Hospital, Sydney, Australia

* Corresponding authors: Jinman Kim(jinman.kim@sydney.edu.au); Euijoon Ahn (euijoon.ahn@jcu.edu.au).

# Abstract

Multimodal learning has advanced medical image segmentation by leveraging textual descriptions to provide semantic context beyond image appearance. Vision-language segmentation models typically require aligned text–image–mask triplets with costly pixel-level annotations, creating an opportunity for text-guided paired generation from limited annotated data. Existing text-guided generative models synthesize aligned text–image pairs but not aligned pixel-level masks, while text-to-image generators remain difficult to adapt when aligned triplets are scarce. More importantly, existing generative approaches are not designed to directly construct such triplets for vision-language segmentation. Hence, we propose mmVAR, a multimodal visual autoregressive framework that generates aligned radiograph–mask pairs from text prompts in low-data settings. mmVAR introduces bidirectional dual-stream cross-attention (BDCA), enabling information exchange between image and mask streams during coarse-to-fine autoregressive decoding, promoting consistency between radiographic appearance and mask geometry. mmVAR further employs domain-adaptive continued pretraining (DACP) on large-scale text–image pairs followed by task-adaptive paired fine-tuning (TAFT) on limited triplets. MIMIC-CXR was used for DACP to establish radiographic text-to-image generative priors, followed by TAFT on QaTa-COV19 and the Tufts Dental Database for chest X-ray (CXR) and dental panoramic X-ray (PX) paired generation. We evaluated downstream utility for CXR infection segmentation and foundation model adaptation for PX abnormality segmentation. mmVAR improved generation fidelity, text–image alignment, and downstream segmentation utility compared with state-of-the-art baselines. These findings establish text-guided paired generation as an effective framework for constructing aligned text–image–mask supervision and advancing vision-language segmentation when annotation is limited.

# 1. Introduction

Medical image segmentation is a foundational task in computer-aided diagnosis, quantitative image analysis, and image-guided clinical decision support [1,2]. Recent advances in multimodal model architectures, particularly vision-language segmentation models, have shown considerable promise by enabling textual descriptions to provide semantic context beyond image appearance alone [3,4]. In segmentation, text can provide clinically meaningful guidance about anatomical structures, pathological findings, and region-specific characteristics, contributing to state-of-the-art performance across various medical modalities [3,5,6]. However, training such models typically requires large-scale aligned text–image–mask triplet data, in which the textual description, medical image, and pixel-level annotation correspond to the same anatomical structure or pathological finding, to learn robust cross-modal representations [5,7]. In medical imaging, collecting such triplets is expensive, labor-intensive, and clinically demanding [8,9]. Therefore, for vision-language segmentation, the key data bottleneck are limited availability of annotated images, and the scarcity of aligned text–image–mask triplets.

Generative artificial intelligence models offer a potential solution to this limitation by synthesizing augmentation data for medical image analysis model training [10]. Recent advances in conditional generation, where generative models incorporate medical texts to guide the synthesis process have improved the controllability of medical image generation [11–13]. For example, RoentGen fine-tuned Stable Diffusion with chest X-rays (CXRs) and corresponding radiology reports, allowing free-form medical text prompts to guide the generation of visually plausible synthetic CXR images [11]. Such controllability is well aligned with medical applications, where the utility of synthetic data depends on both visual realism and whether generated content matches medically meaningful text descriptions [8,11,14]. Nevertheless, image-only text-guided synthesis does not provide the pixel-level masks required for segmentation supervision. Recent methods synthesize images by conditioning on both a text prompt and a manually created segmentation mask [15–17]. Text-guided paired image–mask generation is closer to the needs of vision-language segmentation: from text descriptions to synthesize both a medical image and its corresponding pixel-level mask [18,19]. Together, the prompts, image, and mask form a complete text–image–mask triplet for downstream training. The remaining challenge is three-way consistency: the described finding must appear in the generated image, and the generated mask must occupy the same anatomical or lesion region.

The consistency challenge of conditional generation becomes even more acute in low-data medical settings. High-performing text-guided generative models are typically developed under data-rich conditions, whereas individual vision–language segmentation datasets often small, annotation-intensive, comprising only hundreds of aligned text–image–mask triplets [8,9,20,21]. Under such conditions, it remains difficult to train generative models that can produce high fidelity images while preserving clinically meaningful and prompt-consistent content. This challenge becomes even greater when the generated images must also be associated with pixel-level masks that are spatially consistent with the synthetic images [11,19]. Any mismatch between a synthetic image and its corresponding mask can introduce noisy supervision and directly reduce downstream training effectiveness [19].

For certain medical datasets, effective structural supervision can be further limited by small abnormal regions and fewer cases with informative mask annotation [22]. This is particularly challenging for text-guided paired generation, because the model must infer not only whether an abnormality is present, but also where the corresponding mask should be placed. In addition, radiographic images can differ in native aspect ratio, while fixed square-resolution generative pipelines may require resizing or padding rather than directly training and generating at the native image layout [11,15,23]. Therefore, there remains a clear need for a medical generative framework tailored to low-data settings that can synthesize image–mask pairs from text-only input while preserving visual fidelity, clinical plausibility, spatial consistency and downstream segmentation utility.

To address these unmet needs, we propose mmVAR, a **M**ultimodal **M**edical dual-stream **V**isual **A**uto**R**egressive framework for text-guided paired medical image–mask generation. To our knowledge, mmVAR is the first visual autoregressive framework for this task. Given text prompts alone, mmVAR generates radiographs and their corresponding segmentation masks without requiring predefined structural conditions; together with the text prompts, the generated

image–mask pair form aligned text–image–mask triplets for vision-language segmentation model training. To support paired generation, mmVAR extends text-conditioned visual autoregressive generation from single-image synthesis to coupled image and mask streams. During coarse-to-fine autoregressive decoding, the image stream generates radiographic appearance while the mask stream generates the corresponding segmentation structure. Unlike diffusion-based paired generators that exchange image and mask features throughout iterative denoising [19], mmVAR couples the two streams within the coarse-to-fine next-scale prediction process. We further introduce bidirectional dual-stream cross-attention (BDCA), that couples image appearance and mask geometry during autoregressive decoding. Specifically, BDCA facilitates bidirectional interaction between image and mask streams during autoregressive decoding, enabling the coordinated refinement of radiographic appearance and anatomical structure. By jointly modelling visual and geometric cues, BDCA promotes spatially consistent generation of radiographs and their corresponding segmentation masks.

To further support deployment in medical low-data settings, mmVAR adopts a two-stage adaptation strategy. First, domain-adaptive continued pretraining (DACP) adapts the general-domain generative model to the radiographic image synthesis using large-scale CXR image–report pairs, establishing radiographic text–image generative priors. Second, task-adaptive paired fine-tuning (TAFT) adapts the domain-pretrained model to paired image–mask generation using limited text–image–mask triplets, where the text takes the form of segmentation prompts or radiology reports describing lesion presence, extent, number, and anatomical location [22,24]. By transferring radiographic text–image priors from large-scale report–image pretraining to low-data triplet fine-tuning, DACP–TAFT reduces reliance on training a paired generator from scratch using small annotated datasets. Through this design, mmVAR jointly addresses controllable text-guided generation, image–mask alignment for downstream vision-language segmentation augmentation under low-data settings. The main contributions of this study are as follows:

1. We reformulate text-guided paired medical generation as a new multimodal generation task that synthesizes aligned image–mask pair from text alone, enabling the direct construction of text–image–mask triplets as supervisory data for vision-language segmentation.

2. We propose mmVAR, a visual autoregressive framework for text-guided paired medical image–mask generation, extending text-conditioned VAR modeling from single-image synthesis to coupled multimodal generation.
3. We introduce BDCA, an autoregressive cross-stream interaction mechanism that couples image appearance and mask geometry throughout coarse-to-fine next-scale prediction to enable spatially consistent paired generation.
4. We use a two-stage DACP–TAFT adaptation strategy to transfer knowledge from large-scale report–image collections to low-data paired generation settings.
5. We demonstrate consistent improvements in generation fidelity, text–image alignment, and downstream segmentation performance in CXR and PX benchmarks, highlighting the utility of text-guided paired synthesis for low-data vision-language segmentation.

# 2. Related work

## 2.1 Visual autoregressive generative models

Visual autoregressive (VAR) modelling has recently emerged as a competitive paradigm for image generation [25,26]. Unlike conventional autoregressive image models that generate flattened visual tokens sequentially, VAR reformulates autoregressive image synthesis as coarse-to-fine next-scale prediction, where each step predicts the token map at a higher resolution conditioned on preceding lower-resolution maps [25]. VAR is proven to achieve strong image generation quality, inference efficiency, data efficiency, and scalability relative to prior autoregressive baselines and competitive diffusion transformers [25]. Building on this line, Infinity [26] extends VAR generation to high-resolution text-to-image synthesis by predicting next-scale visual representations as bitwise labels rather than index-wise token labels, while using text embeddings to guide the visual autoregressive decoding process. It further demonstrates strong prompt-following capability and competitive performance against recent diffusion-based text-to-image models in natural-image generation [26]. Together, these studies establish VAR-style modelling as a strong generative backbone for text-guided image synthesis.

## 2.2 Medical image generation for segmentation augmentation

Medical image generation for segmentation augmentation aims to synthesize training samples with corresponding pixel-level annotations [10,15,19,27]. For vision-language segmentation, the desired synthetic sample is a complete text–image–mask triplet, that is not produced by earlier non-text-guided models that rely on joint multi-channel formulations to synthesize images and masks together or on mask-to-image generation [18,23,27]. Although such Generative Adversarial Network (GAN) based designs can preserve spatial alignment, they do not provide text-aligned samples for vision-language model training. An alternative approach is text-guided structure-conditioned synthesis, which use externally supplied segmentation masks, edge maps, or other spatial controls together with text prompts for synthetic image generation, enabling the generated image to remain aligned with the supplied structure for supervised segmentation training [15–17]. However, because the spatial condition is required during inference, these methods depend on available masks and may restrict anatomical or lesion-level variation [15–18]. More recently, MedSegFactory introduced a Stable Diffusion based paired image–mask generation framework, but it relies on large-scale datasets [19,28]. Text-guided medical image–mask paired generation in low-data settings, without external structural controls therefore remains underexplored.

## 2.3 Text-guided medical image segmentation

Text-guided medical image segmentation has shown that textual information can improve dense prediction by providing semantic cues beyond image appearance and by strengthening cross-modal alignment during training [5,6,21,29,30]. Representative methods such as FMISeg and SGSeg use clinical descriptions or reports as text guidance to help localize target regions in medical images [5,6]. BiomedParse further demonstrates the importance of text–image–mask triplets for model training by using large-scale triples of image, segmentation mask, and textual description to support joint segmentation, detection, and recognition across biomedical imaging modalities [21]. Although their model designs differ, they share a common reliance on multimodal training samples with aligned textual descriptions, image content, and pixel-level masks [5,6,21,29]. This has an important implication for synthetic augmentation: for vision-language segmentation models, synthetic supervision should preserve image realism and mask quality and faithful correspondence among the conditioning text, generated image content, and associated mask annotation. Accordingly, a key open challenge is how to produce high-quality text-aligned image–mask pairs for use as text–image–mask triplet for effective vision-language segmentation model training.

## 3. Method

Given only the text prompts, mmVAR generates a synthetic medical image together with its corresponding segmentation mask, with the aim of preserving consistency across the conditioning text, image appearance, and mask geometry. The overall framework is illustrated in Fig. 1. Rather than generating a single image as in conventional text-conditioned VAR models, mmVAR introduces a dual-stream autoregressive formulation that jointly models radiographic appearance and anatomical structure, enabling the synthesis of aligned image–mask pairs through coarse-to-fine prediction of visual token representations. Built upon the pre-trained Infinity backbone [26], mmVAR incorporates the proposed bidirectional dual-stream cross-attention (BDCA) module to explicitly coordinate information exchange between image and mask streams throughout generation.

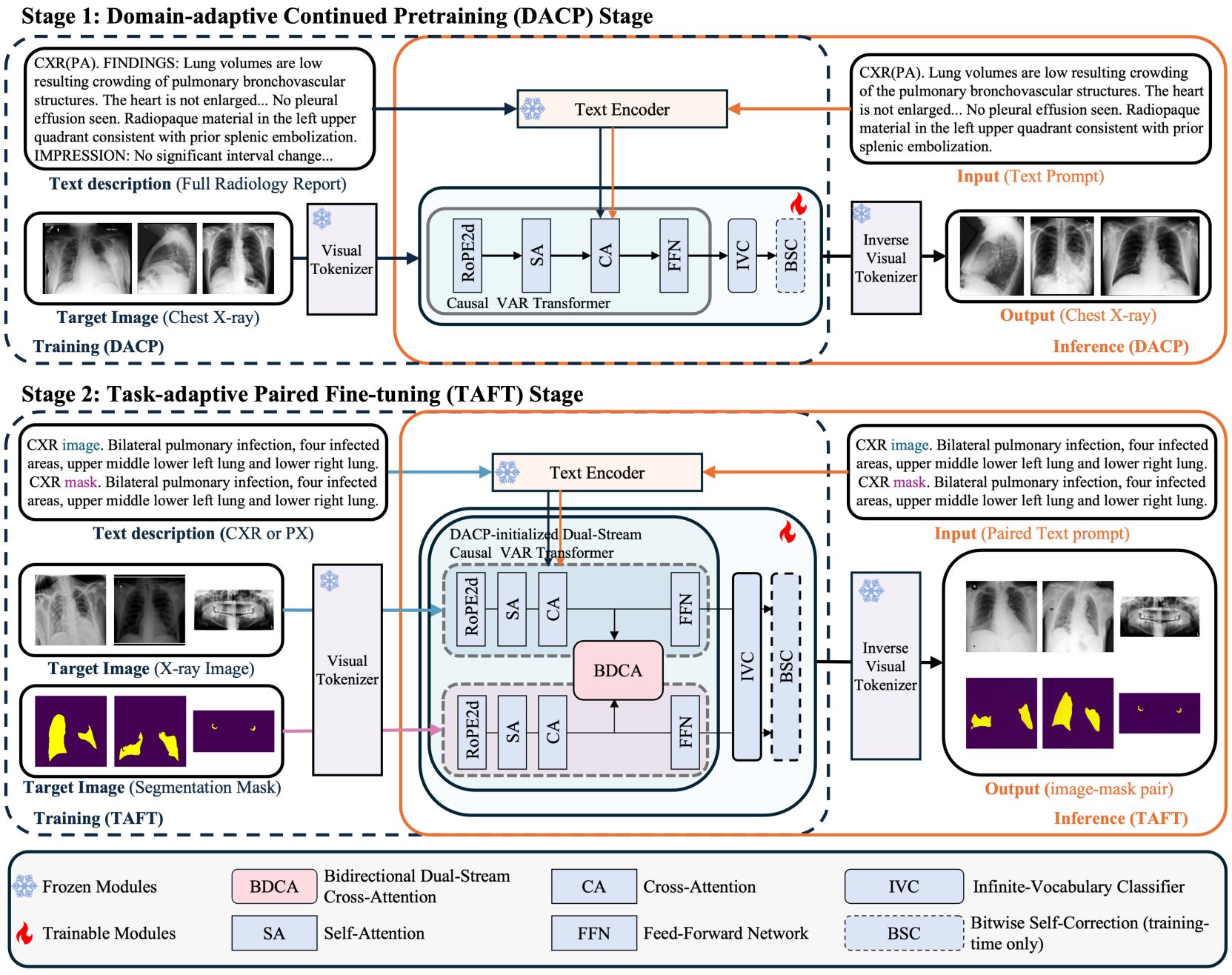

**Figure 1. Overview of our proposed mmVAR framework.** The framework comprises two stages: (1) a *Domain-adaptive Continued Pretraining (DACP)* stage, where the Causal VAR transformer is trained on paired radiology reports and chest X-rays; and (2) a *Task-adaptive Paired Fine-tuning (TAFT)* stage, where text–image–mask triplets are used to enable text-aligned image–mask pairs generated via a Bidirectional Dual-Stream Cross Attention (BDCA) module.

## 3.1 Visual Autoregressive Backbone

mmVAR is built on the Infinity 2B model [26], a bitwise visual autoregressive model consisting of a multi-scale residual visual tokenizer, a causal VAR transformer, a long-context text encoder, an infinite-vocabulary classifier, and bitwise self-correction. During model training, each sample consists of a text prompt $t$ and a corresponding ground-truth image $I$. Following Infinity [26], the visual tokenizer first encodes $I$ into a continuous feature map $F \in \mathbb{R}^{h \times w \times d}$ with stride $s$. It then quantizes the residual feature at each autoregressive scale $k$ to obtain a residual token representation $R_k$. The spatial resolution of $R_k$ gradually increases from coarse to fine across scales. The cumulative feature approximation at scale $k$ is computed as:

$$F_k = \sum_{i=1}^{k} \mathrm{up}\left(R_i, (h, w)\right), \quad (1)$$

where $\mathrm{up}(\cdot)$ denotes bilinear upsampling to the full feature-map resolution. Thus, $R_k$ represents the residual information required to refine the reconstruction beyond the previous coarser scales. The causal VAR transformer predicts these residual representations in a coarse-to-fine next-scale order conditioned on the text embedding. For a text prompt $t$, let $\Psi(t)$ denote the text embedding and let $R_{1:K} = \{R_1, \ldots, R_K\}$ denote the multi-scale residual token representations over $K$ autoregressive scales. Let $p_\theta$ denote the conditional autoregressive likelihood parameterized by the model parameters $\theta$. The text-conditioned autoregressive factorization is:

$$p_\theta(R_{1:K} \mid \Psi(t)) = \prod_{k=1}^{K} p_\theta(R_k \mid R_{<k}, \Psi(t)), \quad (2)$$

where $R_{<k} = \{R_1, \ldots, R_{k-1}\}$ denotes the previously generated coarser-scale representations.

Concretely, Infinity represents each residual vector $R_k(m, n, :)$ using bit labels rather than a single discrete token index. Instead of predicting one class among $V_d = 2^d$ possible visual-token indices, the infinite-vocabulary classifier predicts $d = \log_2(V_d)$ binary labels in parallel, indicating whether each residual dimension is positive or negative. The learning objective is therefore applied at the bit level across autoregressive scales, spatial positions, and residual dimensions. In this work, we retain Infinity’s original bitwise prediction objective and use the pre-trained model to initialize medical-domain adaptation [26]. During domain-adaptive continued pretraining (DACP), this backbone is continued-pretrained on chest radiograph image–report pairs to obtain a radiographic text-to-image checkpoint. This checkpoint provides a domain-adapted single-stream generative prior, which mmVAR extends to text-guided paired image–mask synthesis through coupled image and mask streams in Section 3.2.

## 3.2 Dual-Stream Paired Image–Mask Generation

To extend text-to-image generation to paired image–mask synthesis, mmVAR introduces two coupled VAR streams: an image stream and a mask stream. The image stream learns to generate image token representations, while the mask stream learns to generate the corresponding segmentation-mask token representations. At each VAR block, both streams predict the next-scale visual token representations conditioned on their previously generated coarser-scale tokens and their respective text prompts. The two streams share the DACP-initialized transformer backbone, while stream-specific hidden representations are maintained for the image and mask streams, and BDCA couples these representations inside the transformer blocks. This design preserves VAR coarse-to-fine autoregressive prediction paradigm while enabling explicit image–mask interaction during generation [25]. Let $R_{1:K}^{I}$ and $R_{1:K}^{M}$ denote the multi-scale residual token representations for the image and mask streams, respectively. Let $t^{I}$ and $t^{M}$ denote the respective image and mask prompts, which together form the paired text condition, and let $\Psi(\cdot)$ denote the shared text encoder. The text-conditioned dual-stream autoregressive factorization is:

$$p_{\theta}(R_{1:K}^{I}, R_{1:K}^{M} \mid \Psi(t^{I}), \Psi(t^{M})) = \prod_{k=1}^{K} p_{\theta}\,(R_{k}^{I}, R_{k}^{M} \mid R_{<k}^{I}, R_{<k}^{M}, \Psi(t^{I}), \Psi(t^{M})), \tag{3}$$

where $R_{<k}^{I} = \{R_{1}^{I}, \ldots, R_{k-1}^{I}\}$ and $R_{<k}^{M} = \{R_{1}^{M}, \ldots, R_{k-1}^{M}\}$ denote the previously generated coarser-scale image and mask representations. This factorization expresses coupled next-scale prediction: both representations at scale $k$ are conditioned on the coarser-scale histories and text prompts of both streams.

During inference, mmVAR requires only text prompts for the image and mask streams. The two streams are decoded in a single coupled autoregressive process using the same scale schedule and spatial token grid. At each next-scale prediction step, BDCA exchanges hidden representations between the image and mask streams, allowing radiographic appearance and mask geometry to be updated jointly. For all paired generation inference, we set classifier-free guidance scale (cfg =1) and temperature ($\tau = 1$) to avoid additional guidance or sampling amplification. This setting supports that text-conditioned image–mask consistency is driven primarily by the learned dual-stream generator and BDCA-based cross-stream coupling.

### 3.3 Bidirectional Dual-Stream Cross-Attention (BDCA)

To couple image appearance and mask geometry during paired autoregressive generation, we introduce BDCA as a cross-stream interaction branch within each block of the text-conditioned VAR transformer. The backbone text cross-attention conditions each visual stream on its corresponding prompt, while BDCA operates directly between the image- and mask-stream hidden representations. Through bidirectional cross-attention during next-scale prediction, each stream is updated using information from the other. Let $X^{\mathrm{img}}, X^{\mathrm{msk}} \in \mathbb{R}^{N \times T \times C}$ denote the image-stream and mask-stream hidden representations passed to BDCA, where $N$ is the number of paired samples, $T$ is the token sequence length, and $C$ is the hidden dimension. Shared linear projections are used for both streams, with the query projection mapping $C \rightarrow C$, the joint key/value projection mapping $C \rightarrow 2C$, and the output projection mapping $C \rightarrow C$. BDCA computes bidirectional cross-stream attention as:

$$Z^{\mathrm{img}} = \mathrm{Attn}\left(Q^{\mathrm{img}}, K^{\mathrm{msk}}, V^{\mathrm{msk}}\right), \quad (4a)$$

$$Z^{\mathrm{msk}} = \mathrm{Attn}\left(Q^{\mathrm{msk}}, K^{\mathrm{img}}, V^{\mathrm{img}}\right). \quad (4b)$$

where $\mathrm{Attn}(\cdot)$ denotes scaled dot-product attention, with the backbone autoregressive visibility constraint applied when available. Thus, the image stream receives mask-side structural context, while the mask stream receives image-side appearance context.

The resulting cross-stream representations are projected and fused into each stream through a gated residual update:

$$\hat{X}^{\mathrm{img}} = X^{\mathrm{img}} + \sigma(g)\,\gamma_{\mathrm{BDCA}} \odot \mathrm{Proj}_O(Z^{\mathrm{img}}), \quad (5a)$$

$$\hat{X}^{\mathrm{msk}} = X^{\mathrm{msk}} + \sigma(g)\,\gamma_{\mathrm{BDCA}} \odot \mathrm{Proj}_O(Z^{\mathrm{msk}}). \quad (5b)$$

Here, $\hat{X}^{\mathrm{img}}$ and $\hat{X}^{\mathrm{msk}}$ denote the updated image- and mask-stream representations after BDCA. $\mathrm{Proj}_O(\cdot)$ is the output projection, $\sigma(g)$ is a learnable sigmoid gate controlling the overall BDCA contribution, and $\gamma_{\mathrm{BDCA}}$ is a learnable channel-wise scaling parameter. The symbol $\odot$ denotes element-wise multiplication, which applies $\gamma_{\mathrm{BDCA}}$ channel-wise to the projected BDCA features. Standard stochastic-depth regularization is applied to the BDCA residual branch and is omitted from the notation for clarity. This gated residual formulation allows BDCA to incorporate cross-stream contextual information while preserving separate image and mask representations during paired autoregressive generation.

## 4. Experimental Setup

### 4.1 Dataset

Experiments were conducted on two CXR datasets: MIMIC-CXR [31] and QaTa-COV19 [32] and one PX dataset: the Tufts Dental Database [22].

MIMIC-CXR was used in DACP stage for text-to-image adaptation and generation quality evaluation; it was not used for TAFT because pixel-level masks are unavailable. MIMIC-CXR contains more than 377K CXR images paired with unstructured radiology reports. A subset of 35,058 CXRs was constructed using the CheXpert annotations [33]. To reduce overrepresentation of frequent label combinations, up to 800 images were retained from each observed CheXpert label combination, with stratified sampling across radiographic views. The selected subset was divided into 29,831 images for DACP training and 5,227 held-out images for generation-quality evaluation while preserving the label-combination and view distributions. This training scale was chosen to be broadly comparable with prior text-to-image (CXR) adaptation on MIMIC-CXR [11]. The resulting subset retained representation across all 14 CheXpert label categories in MIMIC-CXR [31].

The QaTa-COV19 [32] dataset comprises of 9258 triplets of CXR, pixel-level infection annotation masks, and structured textual descriptions of infection localization [24]. The text annotations follow a structured format describing whether the infection is unilateral or bilateral, the number of infected regions, and the approximate anatomical locations of the infected areas. A random subset of 1,000 samples from the official training split was used for mmVAR TAFT. The official validation and test splits [34] were retained for downstream segmentation evaluation.

The Tufts Dental Database [22] comprises 1,000 PX images, each annotated with pixel-level masks for dentition and dental abnormalities, along with eye-tracking maps, radiology report text, and audio recordings from expert annotators. Abnormalities are classified into five lesion types: normal, periapical, non-odontogenic, pericoronal, and inter-radicular. In this study, each triplet was composed of a PX image, a pixel-level abnormality annotation mask, and the corresponding radiology report text. For normal cases, the abnormality mask was empty. The dataset was split into 80% training, 10% validation, and 10% testing while maintaining the original class distribution, with 271/33/34 cases containing non-empty abnormality masks in the respective splits.

The triplets QaTa-COV19 [32] and the Tufts Dental Database [22] were used for TAFT evaluation of text-guided paired image–mask synthesis, image-fidelity assessment and data utility for image segmentation under limited-data settings.

## 4.2 Evaluation Metrics

We evaluated mmVAR from two perspectives: generation quality and downstream segmentation utility. The generation quality is evaluated with Fréchet Inception Distance (FID) and Kernel Inception Distance (KID), which measure distributional similarity between generated and real images [35]. Both metrics were computed using InceptionV3 [35] features for standard comparability and TorchXRayVision DenseNet-121 (XRV) [36] features for radiography-specific assessment. Lower FID and KID indicate closer real–synthetic distributional alignment [11,35].

For the QaTa-COV19 dataset [32], infection localization and text–image alignment were both evaluated using the trained SGSeg model [6], which is a QaTa-COV19 language-guided CXR infection segmentation model that exploits location information in text reports and generates location-focused reports for self-guided inference. For infection localization, localization outputs were compared against the reference infection annotations using accuracy, precision, recall, and F1-score. For text–image alignment, report generated from each synthetic image was compared with the corresponding input prompt using BLEU, ROUGE-L, and METEOR [6]. For downstream segmentation utility, segmentation performance was evaluated using Dice score and Intersection over Union (IoU) [5,21,37].

## 4.3 Implementation Details

mmVAR was implemented in PyTorch [38]. In the DACP stage, model was trained at 0.25M pixel setting, approximately equivalent to $512 \times 512$ resolution with aspect-ratio-specific resizing. CXRs were resized to an approximately 512-pixel resolution while preserving the original aspect ratio, to maintain anatomical structure and radiographic appearance. Each image was paired with two text fields extracted from the corresponding radiology report: the impression section, used as a short caption, and the findings section, used as a long caption [31]. These two fields jointly formed the paired textual input. DACP was conducted for 40,000 iterations with a batch size of 8 and a learning rate of $1.875 \times 10^{-4}$, distributed across two NVIDIA RTX A6000 GPUs.

In the TAFT stage, mmVAR was initialized from the DACP checkpoint and fine-tuned using text–image–mask triplets from QaTa-COV19 [32] and the Tufts Dental Database [22]. The model was trained at 0.06M pixel setting, equivalent to $256 \times 256$ resolution while preserving the original aspect ratio of X-ray images. QaTa-COV19 [32] CXR–mask pairs were kept at their native $256 \times 256$ resolution, the Tufts Dental Database [22] PX–mask pairs were resized to 352 x 183 to preserve the PX aspect ratio. TAFT was conducted for 90,000 iterations with a batch size of 2 for joint training of the image and mask streams and a learning rate of $9.4 \times 10^{-5}$ on one NVIDIA RTX A6000 GPU.

At inference, one synthetic sample was generated per conditioning input using seeded stochastic sampling, with the seed initialized at 0 and incremented by the record index. DACP inference produced one synthetic image per text record, whereas TAFT inference produced one paired image and mask per text record. For generation quality evaluation, synthetic images were generated using textual prompts corresponding to the held-out evaluation set for each dataset. The SGSeg [6] model was trained according to the authors’ official instructions and applied to both synthetic images and corresponding real test images to compute text–image alignment metrics. For downstream segmentation evaluation, synthetic data were generated from the same QaTa-COV19 training samples (n=1000) and from all available non-empty abnormality-mask cases in the Tufts Dental Database training splits (n=271). mmVAR and MedSegFactory [19] generated image–mask pairs from the corresponding text prompts. For the structure-conditioned baselines, the corresponding masks and text descriptions from the subset were used as conditioning inputs, and the supplied masks were retained as paired annotations for downstream training. Real validation and test images were not used for generative model or downstream model training.

## 4.4 Baselines

We compared mmVAR with representative image synthesis baselines covering text-to-image generation, structure-conditioned generation, and paired image–mask generation [11,15,19]. For the DACP stage, text-to-image (CXR) generation, we compared to RoentGen [11], a medical-domain text-to-image latent diffusion model adapted using a MIMIC-CXR subset (n=38K). For paired image–mask generation and image segmentation augmentation evaluation, we compared mmVAR with DiffBoost [15], ControlNet [16], GenSeg [18] and MedSegFactory [19]. DiffBoost [15] and ControlNet [16] are text-guided diffusion augmentation framework that uses structural guidance (mask) to synthesize medically constrained images for segmentation training; these methods are included as upper-reference baselines rather than direct task-matched comparisons. GenSeg is a non-text-guided, mask-to-image segmentation augmentation framework that uses a conditional GAN generator to synthesize medical images from supplied segmentation masks. MedSegFactory [19] is a text-guided paired image–mask generation framework based on a dual-stream diffusion model with joint cross-attention.

mmVAR uses a two-stage adaptation framework in which the dual-stream generator is initialized from our DACP checkpoint before TAFT. To evaluate baseline performance under comparable initialization settings, we included both natural-image and medical-domain diffusion initializations. For natural-image initialization, we implemented a ControlNet [16] baseline initialized from Stable Diffusion v1.5 [28]. For medical-domain initialization, we used RoentGen [11] variants for DiffBoost [15]and MedSegFactory [19] adaption. This setting provides stronger radiographic domain diffusion baselines and avoids underestimating these methods due to domain mismatch or limited training data. For GenSeg [18], we followed the released code, fine-tuned its Pix2Pix-based generator and discriminator and used the fine-tuned model for synthetic-image inference, image-fidelity comparison, and downstream segmentation training.

Regarding downstream utility, we used both a unimodal Swin-Unet [37] and a multimodal FMISeg [5] model for QaTa-COV19 [32] infection segmentation. These models were selected as representative state-of-the-art methods for unimodal (image-only) and multimodal (vision-language) medical image segmentation on the QaTa-COV19 dataset, respectively. For the Tufts Dental Database [22], BiomedParse [21] was adapted for dental abnormality detection and segmentation, as it is a biomedical foundation model designed for joint segmentation, detection, and recognition using text–image–mask triplet supervision and text prompt based biomedical image segmentation. These evaluations assess whether synthetic samples generated by different generative frameworks provide useful supervision for different segmentation settings. In both settings, the real-only baseline was trained on the 1,000-sample QaTa-COV19 training subset or on all available real non-empty abnormality mask cases from the 800 Tufts Dental Database training split (n=271). Each augmentation setting used a 1:1 synthetic-to-real ratio, with synthetic samples generated by different generative framework to provide a consistent and controlled comparison across augmentation methods while limiting the influence of synthetic data volume on downstream performance. For each method, uncertainty was estimated by non-parametric bootstrapping [39] over test cases with 1,000 resamples. To assess downstream utility relative to the prespecified task reference, we used one-sided paired permutation tests on matched test cases, with Holm correction applied across method comparisons within each task and metric [40]. Real-only training (1K) was used as the augmentation reference for QaTa-COV19, whereas zero-shot BiomedParse was used as the adaptation reference for the Tufts Dental Database. Dice and IoU are reported as percentages with bootstrap standard deviation (SD). Finally, we conducted ablation studies to quantify the contributions of DACP and BDCA.

# 5. Results

## 5.1 Image Generation Quality

Table 1 presents generation fidelity across the two stages of the proposed adaptation strategy: DACP text-to-image generation on MIMIC-CXR and TAFT paired image–mask generation on QaTa-COV19 and the Tufts Dental Database. During DACP, mmVAR-DACP reduced both FID and KID compared with RoentGen [11], including decreases in InceptionV3-FID from 98.5340 to 42.8961 and XRV-FID from 6.5082 to 0.7601. The particularly large reduction in XRV-FID indicates substantially improved alignment with the radiographic feature distribution, consistent with effective adaptation of the Infinity generative prior [26] to the radiographic domain. During TAFT, mmVAR achieved the best scores across all four fidelity metrics on QaTa-COV19. On the Tufts Dental Database, mmVAR achieved the lowest FID under both InceptionV3 and XRV feature spaces and the lowest XRV-KID while obtaining the second-lowest InceptionV3-KID after ControlNet.

**Table 1.** Image generation fidelity across domain-adaptive continued pretraining and task-adaptive paired fine-tuning. The best results are bolded and second best results are underlined.

| Adaptation Stage | Dataset | Method | Inference condition | FID↓ | | KID↓ | |
| --- | --- | --- | --- | --- | --- | --- | --- |
| | | | | IncepV3 | XRV | IncepV3 | XRV |
| Domain-adaptive Continued Pretraining | MIMIC-CXR | RoentGen | Text | <u>98.5340</u> | <u>6.5082</u> | <u>0.1196</u> | <u>0.0133</u> |
| | | mmVAR-DAPT (ours) | Text | **42.8961** | **0.7601** | **0.0291** | **0.0005** |
| Task Adaptive | QaTa-COV19 | GenSeg | Mask | 303.4226 | 5.9068 | 0.3724 | 0.0100 |
| | | ControlNet | Text+Mask | 91.9171 | <u>3.4532</u> | 0.0718 | <u>0.0055</u> |
| Fine-tuning | | DiffBoost | Text+Mask | 76.5662 | 7.7075 | 0.0517 | 0.0168 |
| | | MedSegFactory | Text | <u>76.4297</u> | 5.5017 | <u>0.0389</u> | 0.0085 |
| | | mmVAR (ours) | Text | **42.2255** | **1.0179** | **0.0283** | **0.0010** |
| | The Tufts Dental Database | GenSeg | Mask | 228.5936 | 2.3535 | 0.2648 | <u>0.0042</u> |
| | | ControlNet | Text+Mask | <u>70.1189</u> | 2.4595 | **0.0445** | 0.0058 |
| | | DiffBoost | Text+Mask | 80.0239 | <u>2.0585</u> | 0.0709 | 0.0045 |
| | | MedSegFactory | Text | 114.9546 | 3.3697 | 0.0744 | 0.0042 |
| | | mmVAR (ours) | Text | **69.7038** | **1.3443** | <u>0.0625</u> | **0.0027** |

Table 2 presents text–image alignment evaluation on QaTa-COV19 using report-generation metrics. A trained SGSeg [6] model was used only for inference on real test CXRs and synthetic CXRs generated from the corresponding text prompts, and the generated reports were compared with the input prompts. Among the synthetic methods, mmVAR achieved the best scores across all metrics and approached the real-reference performance, indicating stronger preservation of prompt-described infection semantics in generated CXRs.

**Table 2.** Text–image alignment evaluation on QaTa-COV19 using report-generation metrics. The best results are bolded and second best results are underlined.

| Source | BL-1 | BL-2 | BL-3 | BL-4 | RG-L | MTR |
|---|---|---|---|---|---|---|
| Real reference | 0.8546 | 0.7867 | 0.7202 | 0.6616 | 0.8361 | 0.8902 |
| ControlNet | 0.7998 | 0.7166 | 0.6337 | 0.5607 | 0.7960 | 0.8490 |
| DiffBoost | <u>0.8324</u> | <u>0.7530</u> | 0.6760 | 0.6104 | <u>0.8193</u> | <u>0.8710</u> |
| MedSegFactory | 0.7905 | 0.7314 | <u>0.6771</u> | <u>0.6323</u> | 0.7987 | 0.8372 |
| mmVAR (ours) | **0.8462** | **0.7859** | **0.7239** | **0.6688** | **0.8568** | **0.8872** |

In Figure 2 we show qualitative comparisons under different generation settings. GenSeg, ControlNet, and DiffBoost are structure-conditioned methods, where the real masks are provided as inputs. Under this setting, their generated images generally follow the spatial layout of the provided masks, and the text-guided structure-conditioned methods produce more plausible radiographic appearance than the non-text-guided GenSeg baseline. In contrast, MedSegFactory and mmVAR perform the text-guided paired generation task, where both the image and mask are inferred from text prompts. For QaTa-COV19, both text-guided paired methods captured pulmonary infection from the prompts, but MedSegFactory often produced masks that were oversized or less spatially consistent with the visible radiographic abnormalities. mmVAR generated more coherent image–mask pairs without using real masks as input. For prompts describing bilateral pulmonary infection, mmVAR placed abnormalities and masks across both lung fields; when the prompt specified upper, middle, or lower regions of the left or right lung, the generated masks were able to follow these location cues more accurately. For the Tufts Dental Database, where abnormality masks are often empty, sparse, or localized to small dental regions, mmVAR also showed stronger text-guided paired generation. In the normal case, mmVAR generated an empty abnormality mask consistent with the prompt. For abnormal cases, mmVAR produced localized masks in anatomically relevant regions, such as the inferior mandibular cortex or posterior molar areas, while maintaining visible correspondence between the generated PX appearance and mask. These qualitative observations are consistent with the quantitative fidelity and text–image alignment results in Tables 1 and 2.

Figure 3 shows a Tufts Dental Database case describing a dense bone island in the left posterior mandible, representing a low-frequency prompt pattern with a very small abnormality region. mmVAR generated PX with a small, localized abnormality mask corresponding to the described region. In contrast, the RoentGen-initialized MedSegFactory retained CXR-like appearance under the same text-only paired-generation setting, while DiffBoost similarly produced a CXR-like image despite additional structural guidance. Stable Diffusion v1.5-initialized ControlNet produced PX-like appearance but showed lower anatomical fidelity.

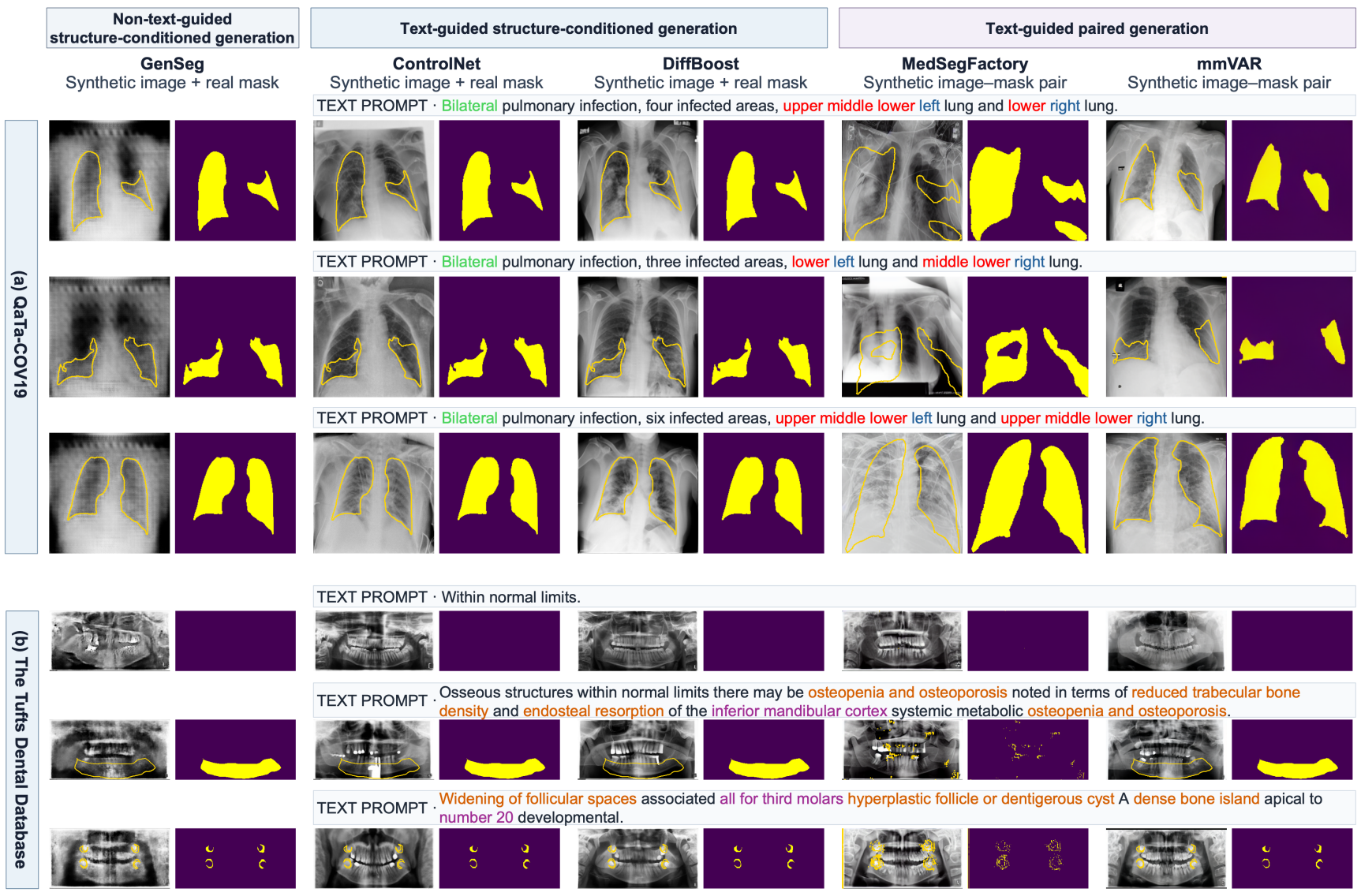

**Figure 2.** Visual comparisons of generated image–mask pairs across comparison methods. (a) CXR infection segmentation examples. (b) PX dental abnormality segmentation examples. Each row shows one reference case and its corresponding text prompt. GenSeg, ControlNet, and DiffBoost use supplied real masks as structural inputs for image synthesis, whereas MedSegFactory and mmVAR generate both image and mask from text prompts. Yellow contours indicate the corresponding mask boundaries.

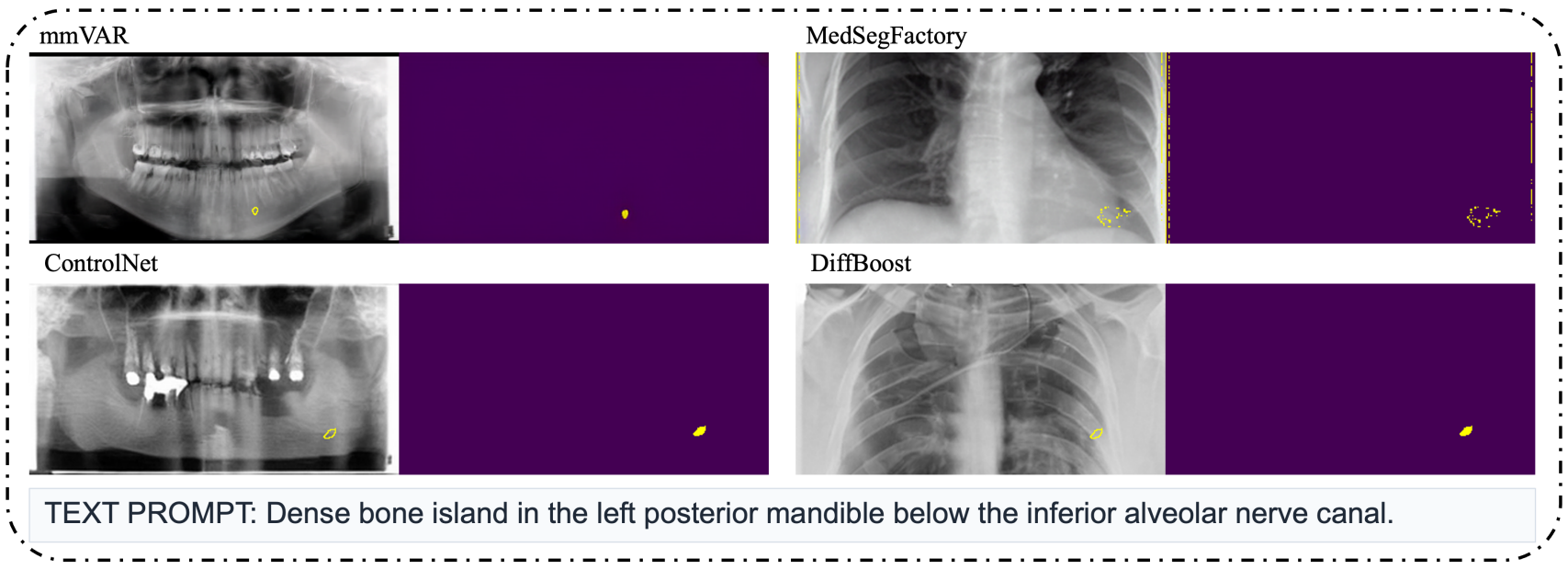

**Figure 3.** Qualitative comparison of text-guided generation methods for a low-frequency dental prompt on the Tufts Dental Database. Yellow contours indicate the corresponding mask boundaries.

## 5.2 Downstream Utility

Table 3 presents the downstream utility of synthetic augmentation under unimodal and multimodal segmentation settings. In the unimodal Swin-Unet [37] setting, mmVAR improved Dice from 72.40% to 73.81% and IoU from 61.78% to 62.97%. In the multimodal FMISeg setting, where text-guided supervision was used during training, mmVAR also achieved the highest Dice and IoU of 88.28% and 79.02%, respectively. Notably, mmVAR-augmented setting was the only setting to significantly improve both Dice and IoU over real-only training in both unimodal and multimodal segmentation ($P<0.01$).

**Table 3.** Synthetic augmentation utility under unimodal and multimodal segmentation settings on QaTa-COV19. Best results are bolded and second best results are underlined. Dice and IoU are reported as percentages (± bootstrap SD). Asterisks denote significant improvements over the corresponding Real-only (1K) baseline based on Holm-adjusted p-values (*$P<0.05$, **$P<0.01$). GenSeg is excluded from the multimodal setting because it is not text-guided and does not produce text–image–mask triplets for multimodal training.

| Tasks | Method | Dice (%) | IoU (%) |
|---|---|---|---|
| Unimodal Segmentation (Swin-Unet) | Real only (1K) | 72.40 ± 0.54 | 61.78 ± 0.58 |
| | GenSeg | 73.11 ± 0.52* | <u>62.56 ± 0.55**</u> |
| | ControlNet | 72.79 ± 0.54 | 62.34 ± 0.57 |
| | DiffBoost | <u>73.30 ± 0.49*</u> | 62.36 ± 0.53 |
| | MedSegFactory | 72.37 ± 0.55 | 61.56 ± 0.59 |
| | mmVAR (Ours) | **73.81 ± 0.50**** | **62.97 ± 0.55**** |
| Multimodal Segmentation (FMISeg) | Real only (1K) | 87.85 ± 0.25 | 78.33 ± 0.39 |
| | ControlNet | 87.57 ± 0.25 | 77.89 ± 0.39 |
| | DiffBoost | <u>87.90 ± 0.25</u> | <u>78.42 ± 0.41</u> |
| | MedSegFactory | 87.49 ± 0.27 | 77.76 ± 0.42 |
| | mmVAR (Ours) | **88.28 ± 0.24**** | **79.02 ± 0.38**** |

Table 4 presents synthetic augmentation utility for adapting BiomedParse [21] to report-guided dental abnormality segmentation on the Tufts Dental Database [22]. The zero-shot BiomedParse model achieved 11.04% Dice and 5.84% IoU, while fine-tuning with real training data increased these scores to 21.33% and 11.94%, respectively. Augmentation with mmVAR further increased performance to 47.10% Dice and 30.81% IoU, corresponding to gains of 36.06 and 24.97 percentage points over zero-shot inference and 25.77 and 18.87 points over real-only fine-tuning. Notably, mmVAR-augmented adaptation setting was the only adaptation setting significantly improve both metrics over zero-shot BiomedParse ($P<0.01$). The wide bootstrap SDs nevertheless indicate substantial case-level heterogeneity in this low-data, text-prompted dental abnormality segmentation.

**Table 4.** Synthetic augmentation utility for BiomedParse adaptation on the Tufts Dental Database. Best results are bolded and second best results are underlined. Dice and IoU are reported as percentages (± bootstrap SD). Asterisks denote significant improvements over the BiomedParse zero-shot baseline based on Holm-adjusted p-values (**$P<0.01$). The zero-shot setting denotes direct BiomedParse inference without fine-tuning on Tufts training data. GenSeg is excluded because it is not text-guided and does not generate text-aligned text–image–mask triplets for model adaptation.

| Task | Method | Dice (%) | IoU (%) |
| --- | --- | --- | --- |
| Report-guided dental abnormality segmentation (BiomedParse) | BiomedParse (Zero-shot) | 11.04 ± 5.63 | 5.84 ± 3.19 |
| | Real only | 21.33 ± 5.34 | 11.94 ± 3.40 |
| | ControlNet | 23.21 ± 6.43 | 13.13 ± 3.99 |
| | DiffBoost | 17.40 ± 4.10 | 9.53 ± 2.45 |
| | MedSegFactory | 15.54 ± 6.08 | 8.43 ± 3.64 |
| | mmVAR (Ours) | **47.10 ± 16.26**** | **30.81 ± 12.82**** |

## 5.3 Ablation study

Table 5 shows the evaluation of the contributions of DACP and BDCA to generation fidelity on QaTa-COV19 and the Tufts Dental Database. The model trained without DACP or BDCA produced the weakest fidelity scores across both datasets. With DACP consistently reduced FID and KID, showing that radiologic domain adaptation substantially improved the fidelity of visual autoregressive CXR and PX generation. Enabling BDCA further improved all fidelity metrics on both datasets, with the full mmVAR model achieving the lowest InceptionV3-FID, XRV-FID, InceptionV3-KID, and XRV-KID. Table 6 further shows the evaluation of infection localization and text–image alignment on QaTa-COV19 dataset. Compared with the baseline, adding DACP improves both the infection localization, and report-generation scores, indicating its effect in adapting the generic visual autoregressive prior to CXR generation. Enabling BDCA further improved localization accuracy, precision, F1-score, and all report-generation metrics. These results indicate that cross-stream image–mask interaction not only supports CXR–mask consistency but also benefits infection localization, and text–image alignment on CXR images.

**Table 5.** Ablation study on generation fidelity on QaTa-COV19 and The Tufts Dental Database. Best results are bolded.

| Dataset | | QaTa-COV19 | | | | The Tufts Dental Database | | | |
|---|---|---|---|---|---|---|---|---|---|
| Components | | FID ↓ | | KID↓ | | FID ↓ | | KID↓ | |
| DACP | BDCA | IncepV3 | XRV | IncepV3 | XRV | IncepV3 | XRV | IncepV3 | XRV |
| ✗ | ✗ | 171.7650 | 7.8512 | 0.1881 | 0.0154 | 100.6158 | 2.0963 | 0.1031 | 0.0045 |
| ✓ | ✗ | 76.9488 | 2.7895 | 0.0548 | 0.0030 | 81.6992 | 1.5509 | 0.0812 | 0.0030 |
| ✓ | ✓ | **42.2255** | **1.0179** | **0.0283** | **0.0010** | **69.7038** | **1.3443** | **0.0625** | **0.0027** |

**Table 6.** Ablation study on infection localization, and prompt alignment on QaTa-COV19 dataset. Best results are bolded.

| Component | | Infection localization | | | | Text–image alignment | | | | | |
|---|---|---|---|---|---|---|---|---|---|---|---|
| DACP | BDCA | Acc | Rec | Pre | F1 | BL-1 | BL-2 | BL-3 | BL-4 | RG-L | MTR |
| ✗ | ✗ | 0.5380 | 0.4245 | 0.7309 | 0.4320 | 0.7273 | 0.6304 | 0.5259 | 0.4279 | 0.7724 | 0.8112 |
| ✓ | ✗ | 0.6153 | 0.5380 | 0.7851 | 0.5827 | 0.7527 | 0.6687 | 0.5815 | 0.4999 | 0.7835 | 0.8239 |
| ✓ | ✓ | **0.7193** | **0.6990** | **0.8296** | **0.7488** | **0.8462** | **0.7859** | **0.7239** | **0.6688** | **0.8568** | **0.8872** |

Figure 4 provides qualitative evidence consistent with the ablation results. Without DACP and BDCA, generated samples show weaker radiographic realism, with blurred CXR appearance and less stable PX anatomical structure. Adding DACP improves radiographic appearance across both datasets, producing more plausible lung fields in QaTa-COV19 and clearer dental anatomy in the Tufts Dental Database. The full mmVAR model further improves visual quality under the same prompts, generating sharper and more anatomically coherent CXR and PX images.

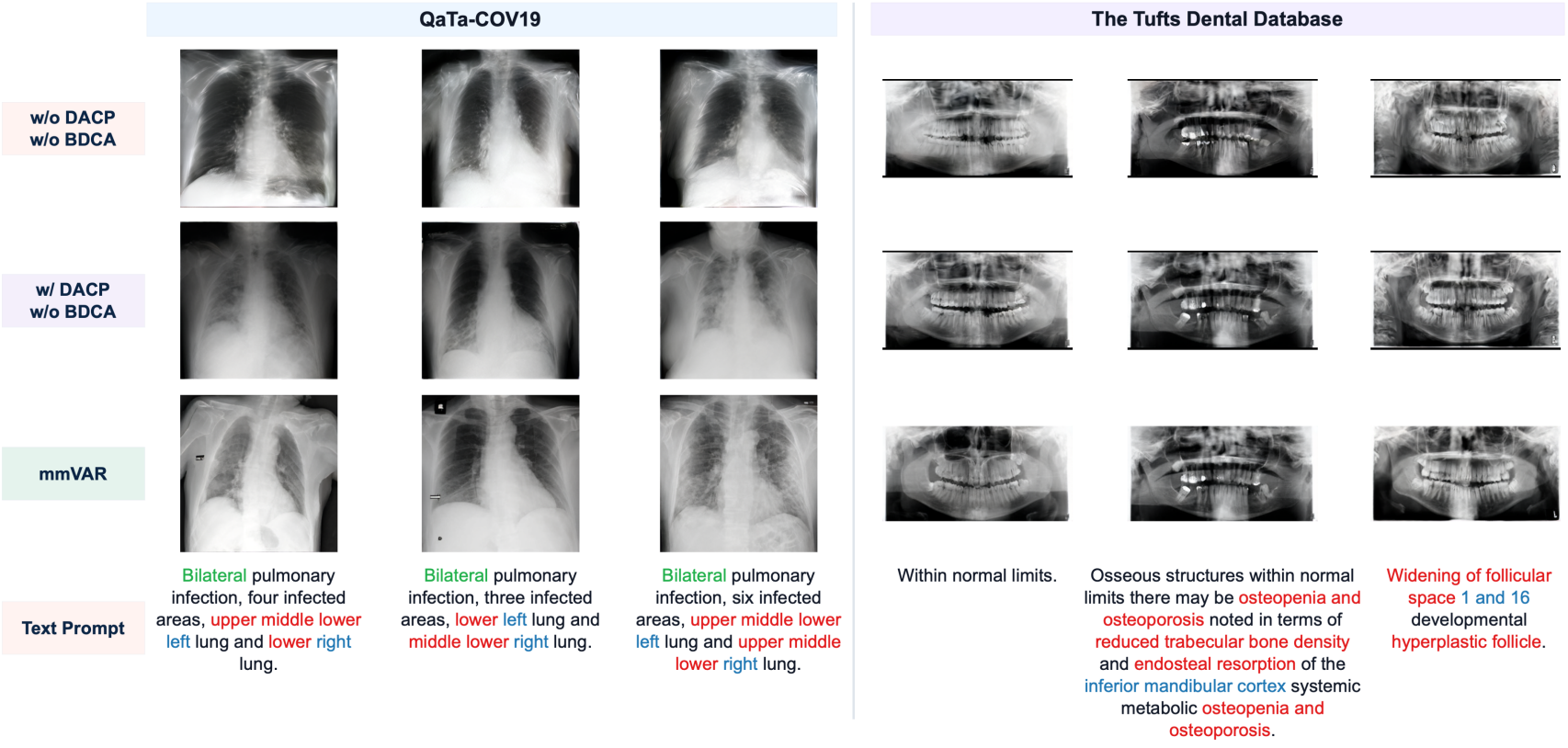

**Figure 4.** Visual ablation of image fidelity across DACP and BDCA configurations on QaTa-COV19 and the Tufts Dental Database.

## 6. Discussion

Our proposed mmVAR is a text-guided framework for paired medical image–mask generation for constructing aligned text–image–mask triplet for vision-language segmentation in low-data settings. mmVAR generates aligned radiograph–mask pairs directly from text prompts without requiring predefined structural conditions; together with the conditioning text, these outputs form text–image–mask triplets for downstream segmentation training. Across CXR infection segmentation and PX dental abnormality segmentation, mmVAR improved generation fidelity, downstream utility under low-data conditions; on QaTa-COV19, it also achieved the strongest text–image alignment among the comparison methods.

A key finding is that paired synthesis under limited triplet supervision benefits substantially from staged medical-domain adaptation. The DACP–TAFT strategy exploits the asymmetry in available supervision: DACP first uses large-scale radiograph–text pairs to establish a domain-adapted generative prior, which then initializes TAFT for paired image–mask generation using limited text–image–mask triplets. This staging reduced the adaptation burden placed on scarce triplet supervision, allowing TAFT to perform task-specific paired adaptation from a radiographic prior rather than directly from the generic Infinity initialization [26]. The ablation results directly support this design: introducing DACP before TAFT consistently improved generation fidelity on both QaTa-COV19 and the Tufts

Dental Database and improved infection localization and text–image alignment on QaTa-COV19 (Tables 5 and 6). These findings indicate that establishing radiographic text–image priors before paired fine-tuning provide a stronger initialization for low-data paired generation. Notably, although DACP was learned exclusively from CXR image–report pairs, its benefit was retained on the Tufts Dental Database, suggesting that learned radiographic priors can remain useful during subsequent adaptation to a distinct dental PX domain with limited aligned triplets.

While DACP–TAFT addresses the scarcity of aligned triplet supervision, the dual-stream formulation with BDCA addresses the modelling requirement of paired generation: generating radiographic appearance and segmentation structure from text prompts alone while preserving correspondence between the two outputs. Without using a predefined structural condition at inference, mmVAR must learn this correspondence rather than inherit it from a supplied mask. BDCA provides explicit cross-stream coupling during coarse-to-fine next-scale prediction, allowing image-side appearance information to inform mask generation and mask-side structural information to inform image generation while preserving stream-specific representations. Beyond its intended role in cross-stream coordination, BDCA yielded broader benefits, further improving generation fidelity on both QaTa-COV19 and the Tufts Dental Database, as well as infection localization and text–image alignment on QaTa-COV19 (Tables 5 and 6). The qualitative ablation in Figure 4 showed corresponding improvements in radiographic appearance with sharper and more anatomically coherent CXR and PX outputs. Together, these findings support the dual-stream formulation with explicit bidirectional interaction as an effective design for text-guided paired image–mask generation within the coarse-to-fine VAR framework.

The comparison with existing synthesis frameworks highlights the importance of both the generation setting and the pretrained model initialization used for low-data paired adaptation. Structure-conditioned methods such as ControlNet [16] and DiffBoost [15] can preserve spatial layout by using supplied masks. GenSeg [18] shows that non-text-guided mask-to-image generation can provide useful conventional image–mask augmentation. However, this does not address the aligned text–image–mask supervision required for vision–language segmentation.

MedSegFactory [19] is the closest task-matched comparison, which infers image–mask pair from text. Importantly, the diffusion baselines did not all rely on natural-image initialization: ControlNet was initialized from Stable Diffusion v1.5 [28], whereas DiffBoost and MedSegFactory were initialized from RoentGen [11] to provide a consistent starting point under limited paired supervision. Against this medical-domain reference, mmVAR-DACP demonstrated substantially stronger radiographic generation fidelity on MIMIC-CXR before mask supervision was introduced (Table 1), indicating a stronger text–image prior for subsequent paired adaptation. One factor that may contribute to this advantage is the richer text conditioning supported by the Infinity [26] backbone, which allows DACP to jointly exploit the impression and findings sections rather than relying on a shorter report representation. This comparison becomes particularly informative in the low-frequency dental case in Figure 3. ControlNet adapted its generic initialization to PX-like appearance but showed lower anatomical fidelity, whereas the RoentGen-initialized DiffBoost and MedSegFactory retained CXR-like appearance despite their radiographic initialization. In contrast, mmVAR adapted an even stronger CXR-derived prior to PX-like appearance while generating a small, localized mask corresponding to the posterior-mandibular finding described by the prompt. Although this single case does not isolate the effect of initialization, together with the dataset-level results, it suggests that the benefit of mmVAR lies not simply in stronger radiographic pretraining, but in a radiographic text–image prior that can remain responsive to fine-grained textual guidance and be effectively transferred to a distinct PX domain from limited aligned triplets.

The downstream experiments provide direct evidence that the synthetic outputs of mmVAR serve as useful segmentation supervision beyond visual fidelity alone. On QaTa-COV19 [32], augmentation with generated image–mask pairs improved Swin-Unet [37] in the unimodal setting, indicating that the synthetic pairs provided effective spatial supervision for infection segmentation (Table 3). The multimodal FMISeg [5] experiment provides a particularly stringent test of the proposed framework for constructing text–image–mask supervision for vision–language segmentation, given the already strong real-only baseline. In this setting, mmVAR was the only augmentation method that significantly improved both Dice and IoU over real-only training (Table 3). This finding is consistent with the intended role of text-guided paired generation: synthetic supervision is most valuable for vision–language segmentation when the generated image-mask pairs remain well aligned with their conditioning text prompts. The stronger text–image alignment observed for mmVAR in Table 2 provides complementary evidence that the generated CXRs preserved the infection-related information described by the prompts.

The Tufts Dental Database extends this downstream evaluation from task-specific segmentation models to adaptation of a pretrained biomedical foundation model. BiomedParse [21] showed limited direct transfer to report-guided dental abnormality segmentation, consistent with the shift from its published CXR use cases to PX. Fine-tuning on the available real abnormality cases improved mean performance but did not significantly outperform zero-shot BiomedParse. In contrast, the mmVAR-augmented adaptation setting significantly improved both metrics relative to the zero-shot reference and yielded substantially higher Dice and IoU than real-only fine-tuning (Table 4). These gains are notable given the wide bootstrap SDs, which we attribute to the difficulty of the dental setting, including limited abnormal cases, variable abnormality categories, and large differences in lesion extent. This result is particularly relevant to the intended use of mmVAR: rather than only improving a task-specific segmentation model, the resulting text–image–mask triplets provide additional multimodal supervision for adapting a strong pretrained biomedical foundation model to an external dental radiography task where aligned real training data are limited.

We identified some limitations. Although mmVAR was evaluated on CXR infection segmentation and PX dental abnormality segmentations, the generalizability to other imaging modalities, anatomical regions, and lesion characteristics warrants further investigation. Quantitative text–image alignment was assessed on QaTa-COV19 using SGSeg [6] as automatic evaluator, as no comparable task-specific report-generation model is currently available for PX. While SGSeg provides an objective measure of consistency between generated CXR and their conditioning text, it cannot fully capture the clinical correctness or diagnostic relevance of generated findings. Consequently, these results should be interpreted as evidence of text-image alignment rather than a substitute for expert clinical evaluation. The dual-stream autoregressive formulation incurs a substantial training-efficiency trade-off: under the same 100-epoch schedule and hardware, mmVAR required approximately 93 hours of training, compared with approximately 32 hours for MedSegFactory [19] and 6 hours for both ControlNet [16] and DiffBoost [15]. This additional computational cost should be weighed against the ability of mmVAR to jointly generate aligned image-mask pairs from text alone, eliminating the need for predefined structural annotations and enabling the direct construction of supervision for vision-language segmentation in low-data settings.

## 7. Conclusion

This study presents mmVAR, a dual-stream visual autoregressive framework for text-guided paired radiograph–mask generation under limited aligned triplet supervision. By generating paired radiograph–mask outputs from text prompts alone, our mmVAR constructs aligned text–image–mask triplets for vision-language segmentation training without requiring predefined structural conditions. The DACP–TAFT adaptation strategy transfers radiographic text–image priors to low-data paired generation, while BDCA coordinates radiographic appearance and mask geometry during coarse-to-fine autoregressive decoding. Across CXR infection segmentation and PX dental abnormality segmentation, mmVAR improved generation fidelity, text–image alignment, and downstream segmentation utility. These findings support text-guided paired generation as a practical route for constructing aligned multimodal supervision when real text–image–mask triplets are scarce.

## CRediT authorship contribution statement

**Xingyue Fu:** Writing – original draft, Methodology, Investigation, Visualization, Validation, Conceptualization. **Euijoon Ahn:** Writing – review & editing, Supervision, Conceptualization, Methodology. **Michael Fulham:** Writing – review & editing, Validation. **Jinman Kim:** Writing – review & editing, Supervision, Project administration, Conceptualization, Resources, Funding acquisition.

## Declaration of Generative AI and AI-assisted technologies in the writing process

During the preparation of this work, the authors used ChatGPT to improve the language and readability of the manuscript. After using this tool, the authors reviewed and edited the content as needed, verified the scientific content and citations against the original sources, and take full responsibility for the content of the publication.

## Declaration of competing interest

The authors declare that they have no known competing financial interests or personal relationships that could have appeared to influence the work reported in this paper.

## Data availability

The datasets are publicly available. Our code will be released at https://github.com/xyfu33/mmVAR.